\pdfoutput=1
\documentclass[11pt]{article}
\usepackage[margin=0.95in]{geometry}
\usepackage{amsmath,amssymb,amsthm,booktabs,graphicx,microtype}
\usepackage[hidelinks]{hyperref}
\newtheorem{proposition}{Proposition}
\newcommand{\R}{\mathbb R}
\title{When Can Recurrent Convolution Stop?\\Channelwise Error Bounds for Damped Fixed-Point Iteration}
\author{Guangzong Chen\\University of Pittsburgh\\\texttt{guangzong@pitt.edu}
\and Binghao Yang\\Chinese Academy of Sciences
\and Kangni Liu\\University of Pittsburgh}
\date{}
\begin{document}
\maketitle
\begin{abstract}
A small update in a weight-tied convolution can reflect slow motion even when the state is far from equilibrium. We derive a stopping rule that converts the observed root-mean-square update in each channel into an upper bound on the remaining state error. For periodic convolution, a matrix of pairwise Fourier gains makes the rule computable from the kernel, activation and damping alone. We show that every entry of the resulting error multiplier is locally necessary for nonnegative kernels with Gaussian error linear units (GELUs), including when the ordinary Euclidean contraction test fails, and that the approximation error vanishes quadratically because $\sigma''(\sqrt2)=0$. In a controlled two-channel experiment with known spatially varying equilibria drawn near GELU's peak slope ($\mathcal N(1,0.5^2)$), the raw update crossed a $10^{-4}$ tolerance prematurely in all 192 runs, by factors of 1.18 to 18.75; at strong coupling and half damping, the median certified stopping time was 93 iterations versus 89 for the oracle state error. Shifting preactivations to $\mathcal N(0,1)$ halves the mean slope relative to the worst-case bound and raises the bound-to-error ratio at stop from 1.21--1.64 to 1.92--4.32, while revealing 89/192 runs where the matrix rule stops earlier than a Perron-weighted scalar bound. Finally, a reducible one-way cascade illustrates convergence certification without a positive Perron vector, and a signed orthogonal kernel illustrates the complementary regime where channelwise majorization loses cancellation that the Euclidean test retains.
\end{abstract}

\section{Introduction}
For a fixed image, a recurrent convolution repeatedly applies the same spatial operator to its current feature map. Weight sharing supports iterative refinement in recognition models~\cite{liang2015recurrent}, and equilibrium models explicitly solve for a fixed point of the hidden state~\cite{bai2019deep}. In either setting, the last update is observable at inference time, while the distance to the eventual equilibrium is unknown. Confusing the two quantities is particularly costly when damped (Mann) iteration~\cite{mann1953mean} makes each update small.

Consider two channels coupled primarily in one direction. An error in the driving channel can continue to feed the receiving channel for many steps. A single Euclidean gain can exceed one because it measures the largest transfer in one step, yet a large one-way transfer can coexist with decay over repeated steps. Conversely, simply testing that both updates are small overlooks the error still to be transferred. We ask how much error could remain, channel by channel, given just the most recent update and the kernel.

Our analysis combines Perov's matrix contraction principle~\cite{perov1964} with the Fourier representation of periodic convolution~\cite{sedghi2019singular}. It complements work on Lipschitz-bounded equilibrium networks, which designs parameterizations and solvers for well-posed implicit models~\cite{revay2020}. Here the object of inference is an \emph{a posteriori} error certificate for an existing explicit iterate. We establish entrywise local sharpness for nonnegative periodic GELU kernels, quantify how preactivation distribution and coupling structure govern conservatism, and delineate the complementary reducible and signed-kernel regimes.

\section{From channel gains to a stopping rule}
Let $h_t$ contain $C$ real channels on a periodic $H\times W$ grid, and let $K*h_t$ denote circular spatial convolution (circular cross-correlation yields identical Fourier magnitudes). With drive $u$ fixed across steps but allowed to vary across pixels, consider the damped iteration~\cite{mann1953mean}
\begin{equation}
 h_{t+1}=F(h_t)=(1-\alpha)h_t+\alpha\,\sigma(K*h_t+u),
 \qquad 0<\alpha\leq1. \label{eq:update}
\end{equation}
The pointwise activation in channel $i$ has global Lipschitz constant $L_i$ (the notation accommodates channel-specific activations $\sigma_i$ applied entrywise to $(K*h_t+u)_i$). Equation~\eqref{eq:update} is forward Euler for $\tau\dot h=-h+\sigma(K*h+u)$ with $\alpha=\Delta t/\tau$; its fixed points solve the same equation for every positive $\alpha$. We analyze its discrete iterates directly.

Write $d_i(x,y)=\|x_i-y_i\|_2/\sqrt{HW}$ and collect these distances in a column $d\in\R^C_{\ge0}$. Let $\widehat K_{ij}(\omega)$ be the unnormalized two-dimensional discrete Fourier transform of the kernel mapping channel $j$ to channel $i$, zero-padded (or wrapped modulo $(H,W)$ if larger than the grid) to $H\times W$ and evaluated at grid frequencies. Define
\[
 A_{ij}=L_i\max_{\omega}|\widehat K_{ij}(\omega)|,\qquad
 B=(1-\alpha)I+\alpha A .
\]
Parseval's identity gives the exact spatial $\ell_2\to\ell_2$ operator norm for each channel pair. By Hermitian symmetry $\widehat K_{ij}(-\omega)=\overline{\widehat K_{ij}(\omega)}$, this maximum is attained on real sinusoidal inputs in $\R^{HW}$. Taking the triangle inequality over incoming channels and applying the pointwise Lipschitz bound yields $d(F(x),F(y))\leq B\,d(x,y)$ componentwise, permitting a different activation slope at every pixel. Applying a Fourier diagonalization to the full nonlinear update would require additional assumptions.

\begin{proposition}[Error after the observed update]\label{prop:tail}
If $\rho(A)<1$, every initial state converges to the unique equilibrium $h_*$, and for $t\geq1$,
\begin{equation}
 d(h_t,h_*)\leq B(I-B)^{-1}\delta_t,\qquad
 \delta_t=d(h_t,h_{t-1}). \label{eq:tail}
\end{equation}
\end{proposition}
\begin{proof}
The nonnegative matrix $A$ has a real eigenvalue $\rho(A)$. For any eigenvalue $\lambda$ of $A$, since $1-\alpha\ge0$ and $\alpha>0$, $|1-\alpha+\alpha\lambda|\le 1-\alpha+\alpha|\lambda|\le 1-\alpha+\alpha\rho(A)$, with equality at $\lambda=\rho(A)$; hence $\rho(B)=1-\alpha+\alpha\rho(A)<1$. Because $B$ is entrywise nonnegative, it preserves componentwise inequalities, so induction yields $\delta_{t+k}\leq B^k\delta_t$ for all $k\ge0$. Since $\rho(B)<1$, the Neumann series $\sum_{k=0}^\infty B^k=(I-B)^{-1}$ converges entrywise and $B^k\to0$. Consequently each channel sequence is Cauchy, and continuity of $F$ implies its limit is a fixed point. For two fixed points, $0\le d\le B^n d\to0$, giving uniqueness. Summing future increments from $k=1$ yields~\eqref{eq:tail}.
\end{proof}

To certify an RMS tolerance $\varepsilon$ in every channel, stop when the largest entry on the right of~\eqref{eq:tail} is at most $\varepsilon$. For fixed kernels, the channel gains cost $O(C^2 HW\log(HW))$ once for $C^2$ spatial FFTs, and forming or factoring $B(I-B)^{-1}$ costs $O(C^3)$ once. Each iteration computes $\delta_t$ in $O(CHW)$ time and applies the resulting multiplier in $O(C^2)$ time. Because $I-B=\alpha(I-A)$, the multiplier equals $\alpha^{-1}(I-A)^{-1}-I$, making an unadjusted threshold on $\delta_t$ particularly misleading at small step sizes $\alpha$.

\paragraph{Euclidean comparison.}
For a common activation bound $L$, the scalar certificate uses
\[
 q=1-\alpha+\alpha L\max_{\omega}\|\widehat K(\omega)\|_2.
\]
For $q<1$, summing a scalar geometric series gives $\|d(h_t,h_*)\|_2\le q\|\delta_t\|_2/(1-q)$ and hence $\max_i d_i(h_t,h_*)\le q\|\delta_t\|_2/(1-q)$. The full channel matrix at each frequency retains signs and relative phases, whereas componentwise majorization retains the direction of channel transfer but discards those cancellations; neither test dominates the other. Notice also that comparing $\max_i d_i$ against $\|\delta_t\|_2$ incurs up to a $\sqrt C$ norm factor when channel updates have comparable magnitude (a global-RMS tolerance on $\|d\|_2/\sqrt C$ avoids this factor, but cannot guarantee every channel individually).

\paragraph{Weighted scalar comparison.}
A stronger scalar comparison uses positive channel weights. If $Bw=rw$ for $w>0$ and $r<1$, then nonnegativity of $B$ implies $r\ge0$, and $\delta_t\leq w\max_i(\delta_{t,i}/w_i)$ gives the vector bound
\[
 \frac{r}{1-r}\,w\max_i(\delta_{t,i}/w_i),
\]
requiring only $O(C)$ operations per iteration after $w$ is computed. Equation~\eqref{eq:tail} is componentwise at least as tight, because its nonnegative multiplier maps $w$ to $rw/(1-r)$, and the two coincide whenever $\delta_t$ is proportional to $w$. However, a \emph{reducible} nonnegative matrix (such as the pure one-way cascade $b=0$ below) admits no strictly positive eigenvector $w>0$, so the exact Perron-weighted scalar rule does not apply directly, whereas Proposition~\ref{prop:tail} remains valid without modification.

\section{Sharpness and failure regimes}
For exact GELU~\cite{hendrycks2016gaussian}, $\sigma(z)=z\Phi(z)$ with $\Phi$ the standard normal distribution function and $\phi$ its density. Its first two derivatives are $\sigma'(z)=\Phi(z)+z\phi(z)$ and $\sigma''(z)=(2-z^2)\phi(z)$, so $\sigma'$ is decreasing on $(-\infty,-\sqrt2)$, increasing on $(-\sqrt2,\sqrt2)$, and decreasing on $(\sqrt2,\infty)$, with limits $0$ at $-\infty$ and $1$ at $+\infty$. By symmetry, $\sigma'(-z)=(1-\Phi(z))-z\phi(z)=1-\sigma'(z)$. Hence the global maximum slope is $L=\Phi(\sqrt2)+\sqrt2\,\phi(\sqrt2)\simeq1.1289$ at $z=\sqrt2$, while the global minimum slope is $1-L\simeq-0.1289$ at $z=-\sqrt2$, whose magnitude $L-1$ is strictly smaller than $L$. The maximizing slope allows all channelwise triangle inequalities to be saturated simultaneously.

\begin{proposition}[Entrywise sharpness on the constant spatial mode]\label{prop:sharp}
Suppose all spatial kernel coefficients are nonnegative, the activation is exact GELU, and $\rho(A)<1$. There exists a single constant drive $u$ such that for each vector $v\geq0$ and family of constant initial states parameterized by $s>0$, as $s\downarrow0$,
\[
 \delta_1=s v+O(s^3),\qquad
 d(h_1,h_*)=s B(I-B)^{-1}v+O(s^3).
\]
Consequently, any matrix $M\in\R^{C\times C}$ satisfying $d(h_1,h_*)\le M\delta_1$ uniformly over drives and initial states for this kernel must satisfy $M_{ij}\ge (B(I-B)^{-1})_{ij}$ for all $i,j$.
\end{proposition}
\begin{proof}
On constant maps, circular convolution acts by the channel matrix $S$ of spatial kernel sums. Nonnegativity implies $|\widehat K_{ij}(\omega)|\le\sum_p K_{ij}[p]=S_{ij}=\widehat K_{ij}(0)$, so $A=LS$. Choose the equilibrium $h_*=\sigma(\sqrt2)\mathbf1$ and the single constant drive $u=\sqrt2\,\mathbf1-Sh_*$. On this invariant subspace, $K*h_*+u=\sqrt2\,\mathbf1$, so $F(h_*)=h_*$ and the derivative of $F$ at $h_*$ equals $B$. Moreover, $\sigma''(\sqrt2)=(2-2)\phi(\sqrt2)=0$, so the quadratic Taylor term vanishes. Let $p=(I-B)^{-1}v$ and initialize $h_0=h_*-sp$. Since $\sigma$ is smooth, Taylor expansion gives $h_1=h_*-sBp+O(s^3)$ and $h_1-h_0=s(I-B)p+O(s^3)=sv+O(s^3)$. Because $p,Bp,v\ge0$ and $s>0$, the reverse triangle inequality ensures that taking channel RMS preserves the leading coefficients (including at zero entries): $\delta_1=sv+O(s^3)$ and $d(h_1,h_*)=sB(I-B)^{-1}v+O(s^3)$. Setting $v=e_j$ in $d(h_1,h_*)\le M\delta_1$, dividing by $s$, and letting $s\downarrow0$ yields $M_{ij}\ge (B(I-B)^{-1})_{ij}$.
\end{proof}

\paragraph{Two complementary examples.}
Take $K_{ij}=S_{ij}P$ for a nonnegative spatial averaging stencil $P$ of unit mass (so $\max_\omega|\widehat P(\omega)|=\widehat P(0)=1$). For
\[
 S=\begin{pmatrix}a&g\\ b&a\end{pmatrix},\quad a,b,g\geq0,
 \qquad \rho(A)=L(a+\sqrt{bg}).
\]
A large $g$ magnifies upstream errors, yet its contribution to the convergence test depends on the return coupling $b$. When $b=0$ and $La<1$, the convergence test $\rho(A)=La$ is independent of $g$, the matrix $B$ is reducible and admits no positive Perron eigenvector, and the off-diagonal error multiplier grows as $Lg/[\alpha(1-La)^2]$. In the opposite direction, set $S=0.6\left(\begin{smallmatrix}1&1\\1&-1\end{smallmatrix}\right)$. Because $S$ is a scaled orthogonal matrix, the undamped Euclidean gain is $0.6\sqrt2 L\simeq0.958<1$, whereas discarding the sign in the second row yields $\rho(A)=1.2L\simeq1.355>1$. Failure of either sufficient test leaves the dynamics undecided.

\section{Numerical study with known equilibria}
We used the two-channel nonnegative family with $a=0.55$, $b=0.03$ and $g\in\{0.15,1.5\}$. On the periodic $16\times16$ grid, $P$ assigns weight $1/2$ to its center and $1/8$ to each of its four axial neighbors. Each run starts at $h_0=0$. We draw preactivations $z_{ijk}$ independently from $\mathcal N(\mu,s_z^2)$, set $h_*=\sigma(z)$ and set $u=z-K*h_*$. This manufactured solution supplies an independent error measurement at every step while keeping local GELU slopes spatially heterogeneous. We reused 32 NumPy PCG64 seeds (0 through 31) across both gains and three damping values $\alpha\in\{0.25,0.5,1\}$, yielding 192 paired double-precision runs per distribution. The tolerance was $10^{-4}$ in maximum channel RMS. We recorded the first iterate meeting each of five criteria: the oracle error against $h_*$, the raw update $\max_i\delta_{t,i}$, the Euclidean bound, the Perron-weighted bound with $w=(\sqrt g,\sqrt b)^\top$, and the channel bound~\eqref{eq:tail}.

\paragraph{Primary experiment: preactivations near peak slope.}
We first draw $z_{ijk}\sim\mathcal N(1,0.5^2)$. Because its mean lies within one standard deviation of $\sqrt2$, the empirical mean GELU slope is $1.0058$, or $89.1\%$ of $L$ (10th--90th percentile $0.78$--$1.13$). Both gains satisfy $\rho(A)<1$ ($0.697$ at $g=0.15$, $0.860$ at $g=1.5$), while $g=1.5$ fails the Euclidean test at zero frequency ($q\in\{1.225,1.450,1.900\}$).

\begin{table}[ht]
\centering
\caption{Primary experiment ($z\sim\mathcal N(1,0.5^2)$, 32 paired fields per row): median first crossing in iterations, channel excess over oracle (median [min, max]), and raw error-to-tolerance ratio at raw exit (min--max). Raw exited prematurely in 32/32 runs in every row. A dash indicates $q\ge1$.}
\label{tab:stops}
\small
\begin{tabular}{rrrrrrrrr}
\toprule
$g$ & $\alpha$ & Oracle & Raw & Eucl. & Wtd. & Chan. & Excess & Raw / $\varepsilon$ \\
\midrule
\csname @@input\endcsname figures/stopping_rows.tex
\bottomrule
\end{tabular}
\end{table}

At weak coupling, all three bounds certified the target accuracy (Table~\ref{tab:stops}). The channel rule stopped within two iterations of the oracle in median time (median bound-to-error ratio at stop $1.21$--$1.30$). As a diagnostic on the $\sqrt C$ norm factor discussed in Section~2, replacing $\|\delta_t\|_2$ with the global RMS $\|\delta_t\|_2/\sqrt2$ yields median crossings of 101, 48 and 22 iterations at $g=0.15$ (0/32 max-channel violations on these runs, though this is not a valid per-channel certificate in general), indicating that part of the weak-coupling gap between Euclidean (105, 50, 23) and channel (103, 49, 22) reflects the norm mismatch alongside $q>\rho(B)$.

\begin{figure}[ht]
\centering\includegraphics[width=.94\linewidth]{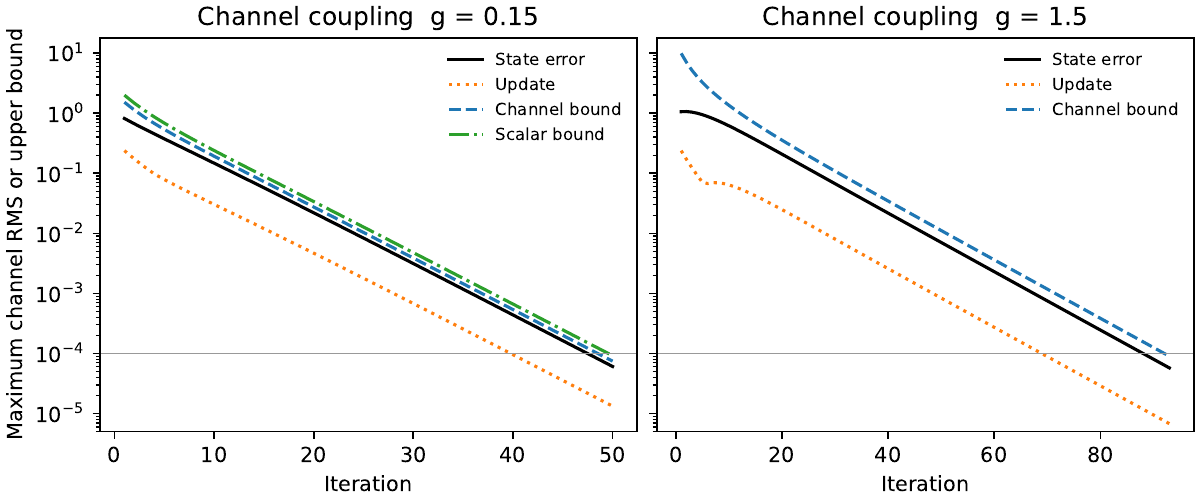}
\caption{Update, state error and computable upper bounds on seed 0 at $\alpha=0.5$ ($z\sim\mathcal N(1,0.5^2)$) using shared vertical limits. The gray line marks the $10^{-4}$ tolerance. The Euclidean scalar curve is omitted for $g=1.5$ because $q\ge1$. Table~\ref{tab:stops} reports the weighted comparison.}
\label{fig:trace}
\end{figure}

At strong coupling, the channel rule stopped within a median of 8, 4 and 2 iterations of the oracle at $\alpha=0.25,0.5,1$ (bound-to-error ratio $1.54$--$1.64$). Across all 192 paired runs, the weighted and channel rules stopped together 159 times, and the channel rule stopped one step earlier in the remaining 33. Raw exits missed the target in every run, with worst violations at small damping and strong coupling (up to $18.75\times$ at $g=1.5,\alpha=0.25$). Figure~\ref{fig:trace} shows the seed-0 trajectories on a common vertical scale; at $g=1.5$, the raw update exhibits a brief non-monotonic rebound between iterations 6 and 7 ($0.0675\to0.0698$) as upstream error feeds the downstream channel before decaying.

\begin{figure}[ht]
\centering\includegraphics[width=.94\linewidth]{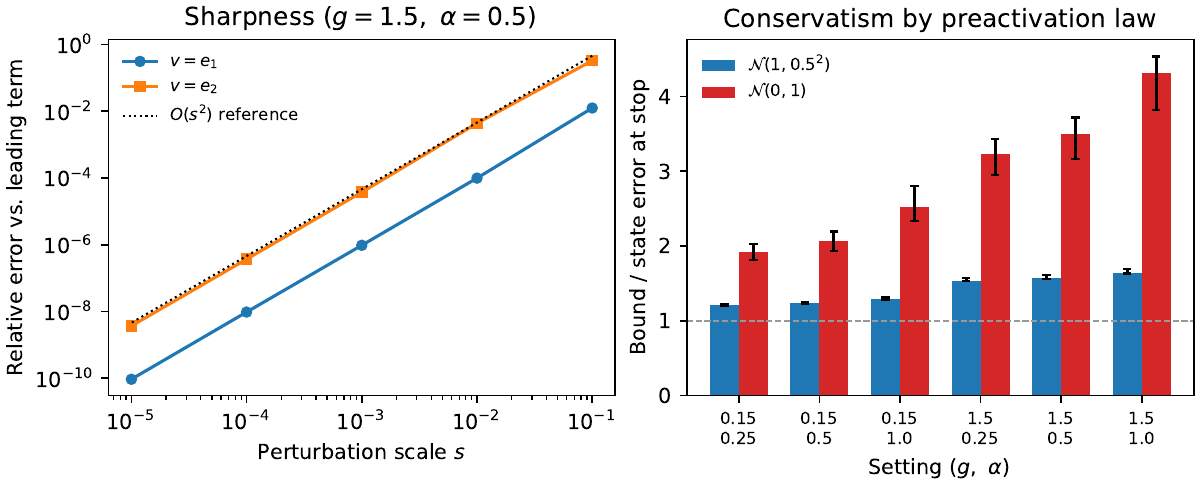}
\caption{Left: numerical verification of Proposition~\ref{prop:sharp} showing $O(s^2)$ relative error decay due to $\sigma''(\sqrt2)=0$. Right: median bound-to-error ratio (with interquartile bars) at certified stopping across the two preactivation distributions.}
\label{fig:sharp}
\end{figure}

\paragraph{Input-distribution sensitivity.}
To test conservatism when local slopes sit farther below $L$, we repeated the exact same 192 paired runs with $z_{ijk}\sim\mathcal N(0,1)$, where the empirical mean GELU slope drops to $0.4999$ ($44.3\%$ of $L$; 10th--90th percentile $-0.10$--$1.10$). Table~\ref{tab:sens} and Figure~\ref{fig:sharp} (right) show that convergence is roughly twice as fast and the bound-to-error ratio at stop rises to $1.92$--$4.32$. Notably, because stopping occurs earlier---before the increments fully align with the Perron mode---the channel rule now beats the weighted scalar rule in 89/192 runs (versus 33/192 in Table~\ref{tab:stops}), improving the median stopping time by 2.5 steps at $g=0.15,\alpha=0.25$ and 1 step at $g=0.15,\alpha=0.5$. Conversely, when $\alpha=1$ and coupling is weak ($g=0.15$), the raw update happened to meet tolerance in all 32 runs (error-to-tolerance ratio $0.47$--$0.93$), though it still failed 30/32 times at $g=1.5,\alpha=1$.

\begin{table}[ht]
\centering
\caption{Sensitivity experiment ($z\sim\mathcal N(0,1)$, same 32 paired seeds): format matches Table~\ref{tab:stops}. Raw missed the target in 32/32 runs except at $(0.15,1)$ (0/32) and $(1.5,1)$ (30/32).}
\label{tab:sens}
\small
\begin{tabular}{rrrrrrrrr}
\toprule
$g$ & $\alpha$ & Oracle & Raw & Eucl. & Wtd. & Chan. & Excess & Raw / $\varepsilon$ \\
\midrule
\csname @@input\endcsname figures/sensitivity_rows.tex
\bottomrule
\end{tabular}
\end{table}

\paragraph{Sharpness, reducible cascade, and signed kernel.}
Figure~\ref{fig:sharp} (left) and Table~\ref{tab:sharp} verify Proposition~\ref{prop:sharp} numerically at $g=1.5,b=0.03,\alpha=0.5$ using the constant drive $u=\sqrt2\,\mathbf1-Sh_*$. Because $\sigma''(\sqrt2)=0$, the relative error against the leading term $sB(I-B)^{-1}v$ shrinks by two orders of magnitude per decade of $s$ (slope $2$ on log--log axes), and the minimum entrywise ratio $d_i(h_1,h_*)/(B(I-B)^{-1}\delta_1)_i$ reaches $1.000000$ by $s=10^{-5}$.

\begin{table}[ht]
\centering
\caption{Numerical check of Proposition~\ref{prop:sharp} ($g=1.5,b=0.03,\alpha=0.5$): relative $\ell_\infty$ error versus $sB(I-B)^{-1}v$ and minimum entrywise ratio $d_i(h_1,h_*)/(B(I-B)^{-1}\delta_1)_i$ for $v\in\{e_1,e_2\}$.}
\label{tab:sharp}
\small
\begin{tabular}{rrrrr}
\toprule
$s$ & Rel.\ err.\ ($e_1$) & Rel.\ err.\ ($e_2$) & Min ratio ($e_1$) & Min ratio ($e_2$) \\
\midrule
\csname @@input\endcsname figures/sharpness_rows.tex
\bottomrule
\end{tabular}
\end{table}

We also evaluated both complementary examples on the same 32 seeds ($z\sim\mathcal N(1,0.5^2),\alpha=0.5$). For the reducible one-way cascade ($b=0,g=1.5$), $\rho(A)=0.621<1$, $q=1.448>1$, and no positive Perron eigenvector exists; Proposition~\ref{prop:tail} still certifies stopping at median 55 versus oracle 54 (excess $1\,[0,1]$, median bound-to-error ratio $1.20$), while raw exits miss 32/32 times by $3.33$--$4.13\times$. For the signed orthogonal kernel ($S=0.6\left(\begin{smallmatrix}1&1\\1&-1\end{smallmatrix}\right)$), $\rho(A)=1.355>1$ prevents channelwise certification, whereas $q=0.979<1$ allows the Euclidean rule to certify stopping at median 159 versus oracle 140 (0/32 violations; raw exits miss 32/32 times by $13.86$--$16.33\times$).

\section{Discussion}
Directional coupling affects both the existence of a convergence certificate and the cost of using it. A weak feedback path can support convergence despite a large one-step gain, while the same forward path amplifies future error in a downstream channel. The matrix tail sum accounts for both effects, handles reducible cascades lacking a positive Perron vector, and outperforms Perron weighting during pre-asymptotic transients (89/192 runs under $\mathcal N(0,1)$). Once increments align with the dominant mode, the $O(C)$ weighted scalar bound captures nearly all of the benefit at lower per-step cost than the $O(C^2)$ matrix multiplier.

The sharpness result specifies the exact price of a guarantee uniform over drives and initial states. Comparing $\mathcal N(1,0.5^2)$ against $\mathcal N(0,1)$ highlights that the remaining slack on typical trajectories comes largely from replacing heterogeneous local slopes with the global maximum $L$. Tighter instance-specific stopping times would therefore require bounds on which activation slopes remain reachable after the current iterate.

Our assumptions delimit translation to trained networks. Circular padding enables exact pairwise Fourier gains; other boundaries require valid operator norms for the implemented layers. Normalization across channels or pixels requires composite Lipschitz bounds, and translating state error into a prediction guarantee requires readout and margin information. Extending the numerical study from controlled two-channel operators to learned multi-channel networks will determine how often certifiable kernels arise, how severely mixed signs inflate $\rho(A)$, and when the channelwise matrix rule offers a favorable accuracy--overhead tradeoff.

\paragraph{Reproducibility.}
All numerical experiments use double-precision arithmetic with NumPy's default PCG64 random generator seeded with integers $0$ through $31$, using the exact parameters specified in Section~4. On every recorded iterate, each channel of the measured error was verified against the channel bound~\eqref{eq:tail} with roundoff allowance $10^{-12}$ (and $10^{-15}$ in the sharpness test).
\bibliographystyle{plain}
\bibliography{references}

\begin{thebibliography}{1}

\bibitem{bai2019deep}
Shaojie Bai, J.~Zico Kolter, and Vladlen Koltun.
\newblock Deep equilibrium models.
\newblock In {\em Advances in Neural Information Processing Systems (NeurIPS
  32)}, volume~32, pages 690--701, 2019.

\bibitem{hendrycks2016gaussian}
Dan Hendrycks and Kevin Gimpel.
\newblock Gaussian error linear units ({GELUs}).
\newblock {\em arXiv preprint arXiv:1606.08415}, 2016.

\bibitem{liang2015recurrent}
Ming Liang and Xiaolin Hu.
\newblock Recurrent convolutional neural network for object recognition.
\newblock In {\em Proceedings of the IEEE Conference on Computer Vision and
  Pattern Recognition (CVPR)}, pages 3367--3375, 2015.

\bibitem{mann1953mean}
W.~Robert Mann.
\newblock Mean value methods in iteration.
\newblock {\em Proceedings of the American Mathematical Society},
  4(3):506--510, 1953.

\bibitem{perov1964}
A.~I. Perov.
\newblock On the {Cauchy} problem for a system of ordinary differential
  equations.
\newblock {\em Priblizhen. Metody Reshen. Differ. Uravn.}, 2:115--134, 1964.

\bibitem{revay2020}
Max Revay, Ruigang Wang, and Ian~R. Manchester.
\newblock Lipschitz bounded equilibrium networks.
\newblock {\em arXiv preprint arXiv:2010.01732}, 2020.

\bibitem{sedghi2019singular}
Hanie Sedghi, Vineet Gupta, and Philip~M. Long.
\newblock The singular values of convolutional layers.
\newblock In {\em International Conference on Learning Representations (ICLR)},
  2019.

\end{thebibliography}
\end{document}